\documentclass[conference]{IEEEtran}

\usepackage{cite}

\usepackage[pdftex]{graphicx}

\usepackage[cmex10]{amsmath}
\usepackage{algorithmic}

\usepackage{array}
\usepackage{booktabs}

\usepackage{url}

\begin{document}

\title{Local Large Language Models on a Consumer Mac\\ Approach Cloud Accuracy but Lag on Long Contexts}

\author{\IEEEauthorblockN{Sarvardin Arman and Adiyet Yerlanuly}
\IEEEauthorblockA{Kazakh-British Technical University\\
Almaty, Kazakhstan}
}

\maketitle

\IEEEpeerreviewmaketitle

\begin{abstract}
Cloud LLMs send every prompt to a third party and charge per token, which is not acceptable for sensitive documents and is prohibitively expensive for large batch jobs. Work on quantization, memory management and edge inference has made local models viable, but this work is typically done in isolation with different hardware and test sets, so there is no real comparison of a local system against hosted models under the same set of requests. This paper sets out to close that gap on standard consumer hardware. We deployed a private, OpenAI-compatible MLX server on an Apple M4 Pro with 48~GB of unified memory, ran a pilot study with both a dense and a mixture-of-experts (MoE) model and then went on to evaluate three local and seven hosted configurations on the same 57 tasks (spanning mathematics, knowledge, instruction following, code, tool calling, refusals and retrieval from contexts of up to 32k tokens). The MoE model was 6x faster than the dense model at the same accuracy. The best local configuration got 55/56 of the graded tasks correct (the best hosted models got 56/56), and returned the first token in 0.19--0.35~s (all hosted models took 0.86--2.30~s). Hosted models were, however, 1.6--6.1x faster at generating text, and it took 70--89~s to answer a question on a 32k-token document locally compared to 2.0--3.7~s in the cloud. The results show that a single consumer machine can be a private assistant for short tasks at no cost per request, with the main limitation being long-context work.
\end{abstract}


\section{Introduction}

Every prompt you send to a cloud-based LLM leaves your machine, gets processed on the provider's infrastructure and you get billed per token. For confidential documents, offline work and large batch jobs this is a very expensive or indeed unacceptable proposition, which is why running the model on your own machine is such an attractive option. The problem is, of course, the hardware. Your own machine has limited memory and computing power, so the model may not fit at all or may be too slow to be of any use~\cite{chen2026ondevice,zheng2025edge,cai2026edge}.

Several lines of research address this issue. Post-training quantization stores the model values in fewer bits: 8-bit~\cite{xiao2023smoothquant} and 4-bit activation-aware~\cite{lin2024awq} schemes achieve significant reductions in memory usage with very little loss in accuracy in the settings evaluated. Paged KV cache management improves the way memory is used during generation and allows a server to serve more requests~\cite{kwon2023pagedattention}. Benchmarks on low-resource devices suggest that speed on its own is a very poor metric of utility, as a fast configuration may end up requiring more memory or more energy~\cite{giedra2026benchmarking}. Beyond the model itself, retrieval-augmented generation allows a local system to answer questions from the user's own documents~\cite{arslan2024rag}, and layer allocation and multi-GPU frameworks allow inference to be distributed across multiple machines~\cite{habibi2025edge,pambudi2026dillema}.

These studies, though, look at individual techniques on different hardware, different models and different test sets, so you can't just combine their results to answer the practical question of ``how does a full local serving system stack up against hosted models when both are getting the same requests?'' You need to answer that question by looking at answer quality, responsiveness, long context and cost all together on normal consumer hardware.

Two characteristics of the current hardware and models point to where a local system will work and where it will fail. Apple Silicon machines have a single large memory pool shared between the CPU and GPU, so a 4-bit model with over 30 billion parameters will fit in 48~GB. A mixture-of-experts (MoE) model only activates a small fraction of its parameters for each token it generates; as token generation on such hardware is bandwidth limited, an MoE model should generate text many times faster than a dense model of comparable size. A local server also avoids the network round trips. A long prompt, on the other hand, is all about raw compute power, and a single consumer chip is far weaker than a data centre accelerator. We therefore expected that a 4-bit MoE model running on a consumer Mac would answer short tasks almost as well as a hosted model and get the first token back much quicker, but would be at least an order of magnitude slower on a long prompt.

To test this hypothesis, we deployed a private OpenAI-compatible model server on an Apple M4 Pro machine with 48~GB of unified memory using the MLX framework\footnote{\url{https://github.com/ml-explore/mlx}}. A pilot ran a dense and an MoE model. We then went on to evaluate three local and seven hosted configurations on the same 57 tasks (across maths, knowledge, instruction following, code, tool calls, refusals and retrieval from contexts up to 32k tokens) and recorded correctness, time to first token, generation speed, long-context latency and API cost.

The aim of this work is to see whether one consumer PC can act as a private LLM server that is pretty much on par with hosted models for the sorts of things we do on a day-to-day basis. To that end, we have four objectives: (1)~build a local server that can take the same requests as a cloud API; (2)~pick a model architecture that the hardware is capable of serving at a useful speed; (3)~design a task suite and a measurement methodology that are identical for both local and hosted models; and (4)~then go on to compare the different configurations on accuracy, latency, long context and cost. The main contributions of the paper are as follows:
\begin{itemize}
\item a reproducible setup of a private, OpenAI-compatible LLM server on a consumer Mac that any OpenAI client can use following just one address change;
\item a bandwidth-based explanation (confirmed by a pilot experiment) of why an MoE model can generate text 6x faster than a dense model on the same hardware;
\item a side-by-side comparison of the 3 local and 7 hosted configs under identical requests: essentially the same accuracy, much faster first tokens locally and 19--45x slower responses on the 32k-token documents;
\item practical guidance on which workloads are appropriate for a local model.
\end{itemize}

Section~\ref{sec:related} reviews the related work. Section~\ref{sec:methods} describes the method. Section~\ref{sec:results} presents the results, and Section~\ref{sec:discussion} discusses their significance, the limitations and future work on private retrieval and distributed inference.

\section{Related Work}\label{sec:related}

\subsection{Model Compression for Local Inference}
Recent surveys all agree that a model needs to be selected with the target hardware in mind, as memory capacity, compute speed and software all have an impact on the outcome~\cite{chen2026ondevice,zheng2025edge,cai2026edge}. Quantization is the most common way of getting a model to fit into the available memory. SmoothQuant shifts the burden of quantization from the activations to the weights and makes 8-bit inference viable~\cite{xiao2023smoothquant}, whereas AWQ is designed to protect the very small number of weights that are actually important for accuracy and is aimed at on-device use~\cite{lin2024awq}. All of these papers report accuracy on perplexity and on a range of academic benchmarks, but they don't actually measure the performance of the quantized model in a real serving system when it's sitting alongside other hosted models.

\subsection{Serving Systems and Edge Benchmarks}
PagedAttention manages the key--value cache in fixed-size blocks and increases the throughput of a serving system~\cite{kwon2023pagedattention}. On personal computers, tools such as llama.cpp and Apple's MLX framework run quantized models and expose local HTTP interfaces, but the surveys above treat these runtimes as components rather than evaluate them as complete services~\cite{chen2026ondevice,cai2026edge}. Giedra et al.~\cite{giedra2026benchmarking} benchmarked LLM inference on limited-resource edge devices and showed that speed must be weighed against memory and energy use. Like most edge benchmarks, their study focuses on throughput and resource use rather than answer quality compared with hosted models.

\subsection{Private Documents and Distributed Inference}
Retrieval-augmented generation (RAG) lets a model answer using documents retrieved at query time~\cite{arslan2024rag}, which is attractive for private archives as long as retrieval also stays local. When one device is insufficient, Habibi and Er{\c{c}}etin~\cite{habibi2025edge} allocate model layers across edge devices with a cost-aware scheduler, and DiLLeMa~\cite{pambudi2026dillema} distributes inference across multi-GPU clusters. Both works address limited resources, but use systems that differ from a single consumer computer.

\subsection{Evaluation Practice}
The surveys~\cite{zheng2025edge,cai2026edge} and Giedra et al.'s edge benchmark~\cite{giedra2026benchmarking} mainly measure latency, throughput, memory, and energy. Answer quality is usually reported separately on public benchmarks such as GSM8K, MMLU, or HumanEval, using their own harnesses. As a result, published scores do not reveal how one local deployment compares with hosted models in both quality and speed at the same time.

\subsection{Research Gap}
The reviewed studies explain how to make models smaller, faster, and easier to serve, but evaluate individual techniques under different conditions. To our knowledge, no study in this body of literature measures the answer quality, responsiveness, long-context latency, and cost of a complete local system against hosted models on one consumer computer under identical requests. This paper addresses that gap; we do not claim that no other such study exists.

\section{Methods}\label{sec:methods}

\subsection{Research Design}
\begin{figure}[!t]
\centering
\includegraphics{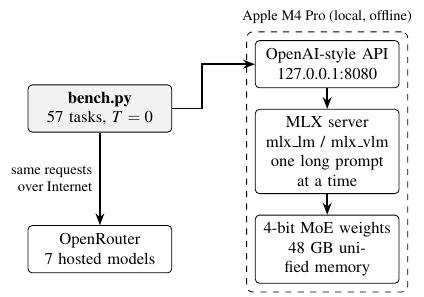}
\caption{Experimental setup. The same benchmark client is used to send identical requests either to the local MLX server (which never leaves the machine) or to hosted models via OpenRouter.}
\label{fig:arch}
\end{figure}

We used a comparative experimental design in two stages. In the pilot stage, we compared a dense and an MoE model on the same hardware to pick the architecture for the main study. In the main stage, we ran one task suite against three local and seven hosted configurations via the same client and under the same settings, so that the only systematic difference between the groups was the serving location. Fig.~\ref{fig:arch} shows the overall setup.

\subsection{Hardware and Serving System}
We used an Apple Mac with an M4 Pro chip, 48~GB of unified memory (approximately 36~GB available to the GPU), and a memory bandwidth of 273~GB/s. The models were run via MLX using the \texttt{mlx\_lm} and \texttt{mlx\_vlm} packages. The server was listening only on 127.0.0.1:8080 and accepted the exact same chat completion requests as the OpenAI API, so an existing OpenAI client could simply be updated to point to that address. The OS service manager (\texttt{launchd}) was used to start the server as part of the boot process.

Practical use highlighted two issues, which in turn determined the final form. Firstly, a number of very long prompts, when processed in parallel, would use up all the memory and crash the server. We therefore ended up queuing the long prompts and processing them one at a time. Secondly, the coding agents running on the server required a 6-hour request timeout, and we were compressing the conversation log at approximately 57k tokens.

\subsection{Analytical Model of Generation Speed}
During decoding, the system reads all the active weights from memory once per generated token. If $N$ is the number of active parameters, $w$ is the number of bits per weight and $B$ is the memory bandwidth, then the upper bound on generation speed is
\begin{equation}
v_{\max} = \frac{B}{M_a}, \qquad M_a \approx \frac{N\, w}{8},
\label{eq:bound}
\end{equation}
where $M_a$ is the number of bytes read per token. For a dense 27B-parameter model in 4-bit format (including quantization scales and the unquantized layers), that is $M_a \approx 15.6$~GB, giving $v_{\max} \approx 273/15.6 \approx 17.5$ tokens/s. An MoE model with 3B active parameters reads roughly an order of magnitude fewer bytes per token, so its bound is several times higher. We define the bandwidth efficiency of a run as
\begin{equation}
\eta = \frac{v_{\text{measured}}}{v_{\max}}.
\label{eq:eta}
\end{equation}
Prompt computation (prefill), on the other hand, multiplies every prompt token by the weights and is compute limited. The model therefore predicts no comparable benefit for local hardware on long prompts.

\subsection{Models and Configurations}
In the pilot, we compared a dense 27B and a 35B-A3B MoE (35B total parameters, ${\sim}3$B active per token) model, both in 4-bit. In the main study, we evaluated three local models: Qwen3.6 35B-A3B Heretic, the same model with thinking mode on, and Ornith-1.5 35B-A3B (all 4-bit MoE models). Heretic is a community variant of Qwen3.6 35B-A3B with the refusal behaviour removed (so the weights are different to the original model). We compared these to seven hosted models: Claude Opus~5.5, Claude Sonnet~5.5, Claude Haiku~5.5, GPT-6 Astra, GPT-6 Luna, DeepSeek~V4.1 Flash and the original Qwen3.6 35B-A3B at full precision. We made the hosted calls via OpenRouter\footnote{\url{https://openrouter.ai}}, which provides the cost of each request.

\subsection{Data: Task Suite}
We wrote a suite of 57 short tasks (\emph{suite\_v2}) in the style of well-established benchmarks (Table~\ref{tab:suite}). A program automatically checks the answers to 56 of the tasks (e.g., by comparing a number, running unit tests on the generated code or checking the structure of a tool call); the final task is not graded. The long-context tasks involve hiding a fact within a text of 4k, 16k or 32k tokens and asking the model to retrieve it (the ``needle in a haystack'' test).

\begin{table}[!t]
\caption{Composition of the Task Suite}
\label{tab:suite}
\centering
\begin{tabular}{@{}lll@{}}
\toprule
Ability & Style of tasks & Typical check \\
\midrule
Mathematics & GSM8K & exact number \\
Knowledge & MMLU & chosen option \\
Instruction following & IFEval & rule checker \\
Code & HumanEval & unit tests \\
Tool calls & BFCL & call structure \\
False refusals & XSTest & answered or not \\
Data extraction & structured output & field values \\
Long context & needle, 4k/16k/32k & retrieved fact \\
\bottomrule
\end{tabular}
\end{table}

\subsection{Experimental Procedure and Metrics}
Algorithm~1 summarizes the procedure. The client sent every task to every configuration with temperature $T=0$ and the same OpenAI-style request format, streamed the response and recorded the timestamps. For each configuration $c$, we computed the following metrics:
\begin{align}
\text{Acc}_c &= \frac{1}{N_t}\sum_{i=1}^{N_t} \mathbf{1}\left[\text{check}_i(a_{c,i})\right], \quad N_t=56, \label{eq:acc}\\
\text{TTFT}_{c,i} &= t^{\text{first}}_{c,i} - t^{\text{send}}_{c,i}, \label{eq:ttft}\\
v_{c,i} &= \frac{n^{\text{out}}_{c,i}}{t^{\text{end}}_{c,i} - t^{\text{first}}_{c,i}}, \label{eq:speed}
\end{align}
where $a_{c,i}$ is the answer to task $i$, $n^{\text{out}}_{c,i}$ is the number of generated tokens, and the times are all client side. Long-context latency is the total time to complete the 32k-token retrieval task, and the cost is the sum of the prices reported by OpenRouter. As each task only ran once, we report 95\% Wilson score intervals for accuracy to show how much of a difference could be due to chance.

\begin{figure}[!t]
\hrule\vspace{2pt}
\textbf{Algorithm 1.} Benchmark procedure
\vspace{2pt}\hrule\vspace{3pt}
\begin{algorithmic}[1]
\REQUIRE task suite $S$, configurations $C$ (local and hosted)
\FORALL{configuration $c \in C$}
  \STATE set endpoint to 127.0.0.1:8080 (local) or OpenRouter (hosted)
  \FORALL{task $i \in S$}
    \STATE $t^{\text{send}} \gets$ now; send request with $T=0$, streaming on
    \STATE $t^{\text{first}} \gets$ time of first streamed token
    \STATE collect answer $a_{c,i}$; $t^{\text{end}} \gets$ now
    \IF{task $i$ is graded}
      \STATE store $\text{check}_i(a_{c,i}) \in \{0,1\}$
    \ENDIF
    \STATE store TTFT, $v_{c,i}$, tokens and reported price
  \ENDFOR
\ENDFOR
\STATE aggregate (\ref{eq:acc})--(\ref{eq:speed}) per configuration
\end{algorithmic}
\vspace{2pt}\hrule
\end{figure}

\subsection{Implementation}
We implemented the benchmark as a Python program (\texttt{bench.py}), which makes use of a single OpenAI-style client for all endpoints and stores the raw answers, timings, token counts and prices for each run. The local side used the MLX framework with the \texttt{mlx\_lm} package for the text models and \texttt{mlx\_vlm} for the multimodal models. The full main experiment was run on 30 October 2026.

\section{Application and Results}\label{sec:results}

\subsection{Pilot: Dense versus Mixture of Experts}
Table~\ref{tab:pilot} shows the pilot results on 16 starter tasks (14 of which were graded). Both models got 13 of the 14 graded tasks correct. The MoE model was 6.1x faster at generating text (83.7 vs 13.7 tokens/s) and 14x faster at reading an 8k-token prompt. The dense model achieved 13.7 of the 17.5 tokens/s predicted by (\ref{eq:bound}), i.e., a bandwidth efficiency $\eta \approx 78\%$ according to (\ref{eq:eta}). This again confirms that decoding on this hardware is bandwidth limited. The MoE model required more peak memory on a 32k-token prompt (31.3 vs 26.6~GB), as it has a higher total parameter count. We therefore opted for the 35B-A3B MoE models for the main study.

\begin{table}[!t]
\caption{Pilot: Dense 27B and MoE 35B-A3B on the M4 Pro (4-bit)}
\label{tab:pilot}
\centering
\begin{tabular}{@{}lrr@{}}
\toprule
Measure & Dense 27B & MoE 35B-A3B \\
\midrule
Correct answers & 13 / 14 & 13 / 14 \\
Generation speed (tokens/s) & 13.7 & 83.7 \\
Reading an 8k-token prompt (s) & 145 & 10.3 \\
Reading a 32k-token prompt (s) & 464 & 55.6 \\
Peak memory, 32k prompt (GB) & 26.6 & 31.3 \\
\bottomrule
\end{tabular}
\end{table}

\subsection{Accuracy}
\begin{figure}[!t]
\centering
\includegraphics{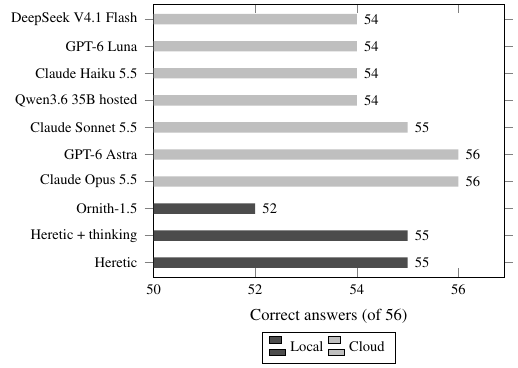}
\caption{Correct answers on 56 graded tasks. Dark bars are the on-device configurations on the M4 Pro; light bars are the hosted models. The axis starts at 50 to make the differences obvious.}
\label{fig:acc}
\end{figure}

Table~\ref{tab:main} and Fig.~\ref{fig:acc} show the main results. The best local configuration, Heretic, got 55 of 56 of the graded tasks correct. Only Claude Opus~5.5 and GPT-6 Astra scored better (56 of 56), and Claude Sonnet~5.5 was also at 55 of 56. Heretic failed just one task (the one which asked for a sentence about cats without the letter ``e''). It got all eight code tasks, all four tool-call tasks, all three data extraction tasks and all three long-context retrieval tasks correct. Ornith-1.5 was faster (71 vs 57 tokens/s) and used less memory (24.8 vs 26.8~GB), but failed four tasks. The thinking mode didn't change Heretic's score (55 of 56) but did increase the run time from 279~s to 1{,}420~s (a good fivefold increase).

The 95\% Wilson intervals overlap for all the configurations: 90.6--99.7\% for 55 of 56, 87.9--99.0\% for 54 of 56 and 93.6--100\% for 56 of 56. A one-task difference is therefore within the noise of a single run, and the suite cannot rank the strongest models.

\begin{table*}[!t]
\caption{Main Results on 56 Graded Tasks (One Run per Task, $T=0$)}
\label{tab:main}
\centering
\begin{tabular}{@{}llcrrrr@{}}
\toprule
Configuration & Where & Correct & TTFT (s) & Generation (tokens/s) & 32k retrieval (s) & Cost of run (USD) \\
\midrule
Qwen3.6 35B-A3B Heretic & Local & 55/56 & 0.25 & 57 & 89 & 0 \\
Heretic + thinking & Local & 55/56 & 0.35 & 58 & 76 & 0 \\
Ornith-1.5 35B-A3B & Local & 52/56 & 0.19 & 71 & 70 & 0 \\
\midrule
Claude Opus 5.5 & Cloud & 56/56 & 2.30 & 345 & 3.7 & 0.570 \\
GPT-6 Astra & Cloud & 56/56 & 1.78 & 89 & 3.1 & 0.920 \\
Claude Sonnet 5.5 & Cloud & 55/56 & 1.05 & 170 & 2.6 & 0.280 \\
Qwen3.6 35B-A3B (hosted) & Cloud & 54/56 & 0.86 & 163 & 3.5 & 0.012 \\
Claude Haiku 5.5 & Cloud & 54/56 & 1.10 & 278 & 2.2 & 0.014 \\
GPT-6 Luna & Cloud & 54/56 & 1.54 & 123 & 2.2 & 0.010 \\
DeepSeek V4.1 Flash & Cloud & 54/56 & 1.02 & 164 & 2.0 & 0.003 \\
\bottomrule
\end{tabular}
\end{table*}

\subsection{Responsiveness}
\begin{figure}[!t]
\centering
\includegraphics{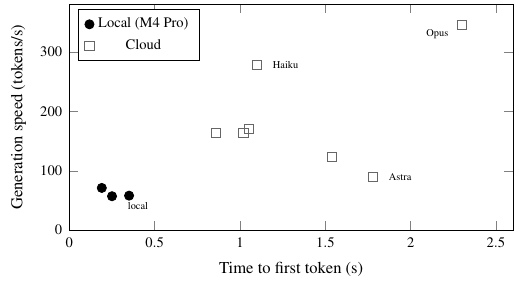}
\caption{Responsiveness. Local models (filled circles) return the first token sooner, hosted models (squares) generate the rest of the answer faster.}
\label{fig:speed}
\end{figure}

Fig.~\ref{fig:speed} plots time to first token (TTFT) against generation speed. The local configs were answering in 0.19--0.35~s (2.5 to 12x faster than the hosted models at 0.86--2.30~s, as a local request has no network round trip and no queue). Once the first token was produced, however, the hosted models were generating text 1.6 to 6.1 times faster than Heretic (89--345 vs 57 tokens/s). A local Mac at 57--71 tokens/s would therefore be producing circa 205{,}000--256{,}000 tokens per hour with no interruption.

\subsection{Long Contexts}
\begin{figure}[!t]
\centering
\includegraphics{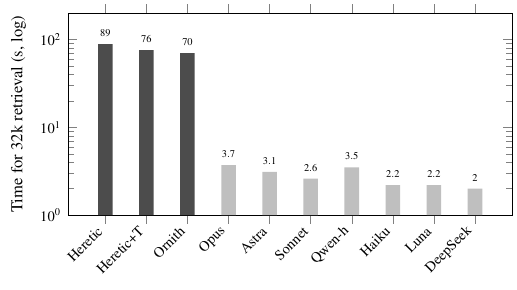}
\caption{Time to answer a question about a 32k-token document (log scale). The local configurations (dark) are 19 to 45 times slower than the hosted models (light).}
\label{fig:long}
\end{figure}

Long documents were by far the Achilles heel of the local system (Fig.~\ref{fig:long}). A 32k-token document took 70--89~s to answer on the Mac and 2.0--3.7~s in the cloud (19 to 45 times slower locally). That's exactly what you'd expect given the introduction: prefill is compute bound, and a single consumer chip simply can't match the performance of data centre accelerators. The local model did, however, get the right fact in all three of the long-context tasks.

\subsection{Cost}
The entire cloud run of the seven configurations came in at \$1.81. That ranged from \$0.003 for DeepSeek~V4.1 Flash to \$0.92 for GPT-6 Astra. The local runs had no per-request cost at all. Their only running cost is electricity, and we didn't measure that in this stage.

\subsection{Practical Applications}
The results point to four workloads where a local model is a good fit. \emph{Private document review:} a clinic or law firm could ask questions about their records without the data ever leaving the organisation. The local model passed all of the long-context retrieval tasks without any data leaving the organisation, at a cost of about 1--1.5 minutes per 32k-token document. \emph{In-house coding agent:} the local model solved all of the code and tool-call tasks, and our server is already running coding agents on jobs of up to 6 hours duration. \emph{Overnight batch jobs:} things like ticket sorting or invoice field extraction have no user waiting on them, so a throughput of around 200k tokens per hour with no token cost is more than adequate. \emph{Teaching and offline work:} a university lab could have an assistant on hand whose data would stay within the lab, with the fastest first response in our tests.

\section{Discussion and Conclusion}\label{sec:discussion}

\subsection{Summary and Interpretation}
This study looked at whether one consumer computer could be a private LLM server that comes close to the hosted models. For short tasks, the answer is pretty much yes. A 4-bit MoE model on an M4 Pro got 55/56 of the graded tasks correct, just one task behind the best of the hosted models and equal to or better than the other five. It also returned the first token faster than any of the hosted models. The issues are with generation speed and, most significantly, with long prompts, where the local system was more than an order of magnitude slower.

These results are consistent with the bandwidth model of (\ref{eq:bound}), in that the dense model hit 78\% of its bandwidth limit and the MoE model, which reads roughly an order of magnitude fewer bytes per token, was six times faster to decode. They also bear out the observation of Giedra et al.~\cite{giedra2026benchmarking} that speed is not the sole determinant of usefulness: the fastest local model (Ornith) was by far the least accurate. In practice, then, the decision between local and cloud is workload dependent. For interactive work on non-confidential data and long documents, the cloud is still the way to go. For confidential data, offline work and long batch jobs, the local model is clearly the better option. The local server presents the same interface as the cloud, so a router could simply route each request to the appropriate side by changing the address.

\subsection{Limitations}
The study has a number of limitations. Firstly, each task only ran once, so a difference of one task is just within the noise (as the overlapping confidence intervals demonstrate). Secondly, the tasks are all fairly easy for the best models, with two of the hosted models achieving the maximum score, so the suite isn't able to separate them. Thirdly, Heretic has different weights from the hosted Qwen3.6 model, so the 55 vs 54 correct answers doesn't in any way demonstrate that 4-bit quantization preserves quality. Fourthly, the pilot and the main study used different model variants and different task sets, which is why the generation speed (83.7 vs 57 tokens/s) and the 32k latency (55.6 vs 70--89~s) are different between Tables~\ref{tab:pilot} and~\ref{tab:main}; we consider Table~\ref{tab:main} to be the main result. Finally, we tested one user at a time on one machine and didn't measure energy use.

\subsection{Future Work}
We plan to deal with these limitations in three ways. To improve the benchmark, we'll run every task at least 3 times, add in some harder multi-step agent and vision tasks and measure energy per token using the macOS \texttt{powermetrics} tool. To build private infrastructure, we'll put a gateway (with accounts, keys and local logs) in front of the server, integrate that into our desktop app, add in local RAG over our organisational documents~\cite{arslan2024rag} and run load tests with a few users. To scale beyond a single machine, we'll connect a few machines together into a private cluster with a request router and split the large models across the machines, following the approaches in~\cite{habibi2025edge} and~\cite{pambudi2026dillema}.

\subsection{Conclusion}
A fully local LLM on a single consumer Mac achieved near-cloud levels of accuracy on short, everyday tasks, was faster at the first token and cost nothing per request. It just produced text more slowly and was 19 to 45 times slower at processing long documents than the hosted models. These results are in line with the bandwidth and compute constraints of consumer hardware and demonstrate that a single PC is already a viable private assistant for confidential, offline and batch work. The main bottleneck for long context remains.

\bibliography{export}

\end{document}